\documentclass[10pt,letterpaper,twocolumn]{article}

\usepackage[margin=0.75in,columnsep=0.25in]{geometry}
\usepackage{microtype}
\usepackage{graphicx}
\usepackage{tikz}
\usetikzlibrary{arrows.meta}
\usepackage{float}
\usepackage{placeins}

\usepackage{booktabs}
\usepackage{multirow}
\usepackage{amsmath}
\usepackage{amssymb}
\usepackage{mathtools}
\usepackage[authoryear,round]{natbib}
\setcitestyle{citesep={;},aysep={,},yysep={;}}
\let\cite\citep
\usepackage{abstract}
\usepackage{authblk}
\usepackage{xurl}
\usepackage[hidelinks]{hyperref}
\def\sysname{DFusion}

\IfFileExists{arxiv/main.tex}{}{}

\hypersetup{
  pdftitle={Feeding Draft Models Richer Target Features: Sparse Feature Fusion and Slot Mixing for Speculative Decoding},
  pdfauthor={Rui Guo, Xiandong Zhao, Tiantian Han, Lu Tian}
}

\usepackage{xcolor}

\usepackage{iftex}
\ifPDFTeX
  \usepackage[T1]{fontenc}
  \usepackage{mathptmx}
\else
  \usepackage{fontspec}
\fi

\newcommand{\SSM}{SSM}
\newcommand{\R}{\mathbb{R}}
\newcommand{\rms}{\mathrm{RMSNorm}}
\newcommand{\Attn}{\mathrm{Attn}}
\newcommand{\Mix}{\mathrm{Mix}}

\DeclareMathOperator{\softmax}{softmax}

\title{Feeding Draft Models Richer Target Features: Sparse Feature Fusion and Slot Mixing for Speculative Decoding}
\author{Rui Guo, Xiandong Zhao, Tiantian Han, Lu Tian\thanks{Corresponding author.}}
\affil{SiOrigin, China\\
{\normalfont\small
\href{mailto:rguo@siorigin.com}{rguo@siorigin.com};
\href{mailto:zhaoxiandong@siorigin.com}{zhaoxiandong@siorigin.com};
\href{mailto:tthan@siorigin.com}{tthan@siorigin.com};
\href{mailto:tianlu@siorigin.com}{tianlu@siorigin.com}}}
\date{}

\begin{document}

\twocolumn[
\maketitle
\begin{onecolabstract}
Block-parallel speculative decoding accelerates large language model inference by drafting multiple tokens in one forward pass and verifying them in parallel, while preserving the target model's output distribution. Despite the computational benefits of eliminating sequential drafting, the resulting one-pass design creates two structural challenges: the drafter must gather rich target context at once without excessive capture and aggregation overhead, and differentiate all mask slots without iterative feedback. In response, we present \sysname, a plug-and-play architecture that co-designs training and serving to address both bottlenecks. \SSM{} (\textbf{S}parsity-driven \textbf{S}ource \textbf{M}ixing) enriches target-feature conditioning and learns sparse source mixtures, which are accumulated directly in the target forward pass to reduce serving overhead. SlotMix introduces signed per-channel slot operators at residual boundaries, enabling efficient differentiation of draft slots. In addition, \sysname{} can be smoothly integrated into mainstream block-parallel drafter architectures, including DFLASH2, DSpark, and Domino, in a plug-and-play manner. Through a prototype implementation on SGLang and comprehensive experiments with Qwen3-4B on six benchmarks, \sysname{} improves acceptance length by up to 5.9\% and output TPS by up to 13.8\% compared with state-of-the-art block-parallel drafters.
\end{onecolabstract}
\vspace{1em}
]
\saythanks

\section{Introduction}
\label{sec:introduction}

{For coding agents and personal assistants, the output of a
large language model (LLM) can determine what happens next: which
command to execute, which tool to invoke, or which information to
retrieve~\cite{yang2024sweagent,yoran2024assistantbench}.
In such workflows, generation is part of task execution, and waiting
for model outputs delays subsequent actions.
Standard autoregressive (AR) decoding incurs this waiting one token
at a time, with each token requiring a target-model forward
pass~\cite{leviathan2023fast}.
Speculative decoding~\cite{leviathan2023fast,chen2023accelerating}
eliminates this sequential bottleneck: a lightweight draft model
rapidly proposes $k$ candidate tokens, which the target model verifies
in a single parallel forward pass, preserving lossless output quality.}

\begin{figure}[htbp]
\centering
\includegraphics[width=\columnwidth]{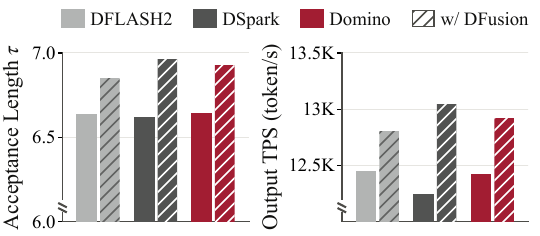}
\caption{Mean acceptance length (left) and mean output TPS (right) over six cross-domain benchmarks spanning math, coding, and chat, served by SGLang~\cite{zheng2024sglang} at concurrency $32$ and Temperature${=}0$ (greedy decoding). All models use identical training data and configuration.}
\label{fig:intro-main-results}
\end{figure}

{Existing speculative decoding backbones mainly take two forms: AR
draft models and block-parallel draft models.
AR draft models~\cite{eagle2024,li2024eagle2,zhang2025hass,li2025eagle3} condition on the
target model's contextual features to draft tokens; however, drafting
$k$ candidate tokens requires $k$ sequential forward passes, whose overhead grows linearly
with $k$.
Block-parallel draft models~\cite{diffuspec2024,specdiff2,pard2025} borrow the structure of
discrete diffusion language models (dLLMs)~\cite{nie2025llada,lou2024sedd}: mask tokens are
appended after the context and decoded in a single forward pass, freeing the compute budget for
deeper drafting networks~\cite{cheng2026dspark} with state-of-the-art acceptance lengths and
end-to-end throughput~\cite{chen2026dflash}.}

{This single-pass design comes at a price: it removes the drafting
loop, and with it the feedback the loop provides.
In an AR drafter, each loop iteration emits one token that immediately joins
the context for the next prediction~\cite{ankner2024hydra}; a dLLM
loops over denoising steps, each conditioned on the tokens already
unmasked~\cite{sahoo2024mdlm}. A block-parallel drafter has
neither form of feedback: within a single pass, it must gather all the context that
the block depends on, and fill in every masked position before
any committed token can help differentiate its representation from the others. This
raises two challenges.}

{\textbf{Challenge 1: How to condition the drafter on richer context at low cost?}
Block-parallel drafters scale to more layers to improve draft quality~\cite{cheng2026dspark},
but each layer must compute context KV representations that the target model has already
processed.
DFlash~\cite{chen2026dflash} addresses this by extracting hidden states from a designated
subset of target layers and directly projecting their concatenation into the drafter's
KV cache via a linear layer.
However, the projection's parameter and compute costs scale as $O(Kd^2)$ for $K$ source
layers of hidden dimension $d$, and scaling to richer conditioning sources incurs overhead
that outweighs the draft quality gains.
Therefore, DFlare~\cite{zhang2026dflare} replaces the linear projection with static
weighted aggregation to reduce overhead, but capturing more source hidden states during
the target's forward pass introduces serving latency.
In contrast, KV-Shot and H-Spec~\cite{liu2026kvshot,hspec2026} directly attend to the
target's KV cache, but these reused key-value states lack an explicit contextual summary
over the entire sequence.
{Therefore, the challenge is the trade-off between draft quality and serving overhead:
higher-quality draft conditioning leads to greater serving overhead.}}

{\textbf{Challenge 2: How to differentiate the mask tokens within a single forward pass?}
Standard multi-step denoising in dLLMs injects freshly unmasked token embeddings at each step
to differentiate remaining positions, but repeating forward passes and vocabulary
projections~\cite{chen2026dflash} is prohibitive for lightweight drafting.
Confined to a single pass, a block drafter inputs identical mask embeddings for all draft slots
(mask positions).
The drafter's attention must attend to both the context and the other mask slots at once,
struggling to produce distinct representations for each slot~\cite{zhang2026dflare,huang2026domino}.
Recent semi-autoregressive designs~\cite{huang2026domino,cheng2026dspark} append recurrent heads
after the backbone, but this adds sequential latency without breaking representation coupling
inside the transformer layers.
{The challenge is therefore differentiating the latent representations across draft slots
to improve drafting quality, while incurring minimal computational and latency overhead.}}

We present \textbf{\sysname}, a plug-and-play architecture that enhances existing
block-parallel drafters to overcome both challenges.
To resolve Challenge 1, we introduce \SSM{} (\textbf{S}parsity-driven \textbf{S}ource \textbf{M}ixing), a sparse capture mechanism
that enriches target-feature conditioning while limiting serving overhead.
To resolve Challenge 2, we introduce SlotMix, a lightweight mixer on the residual stream
that differentiates inter-slot latent representations.
\sysname{} improves both mean
acceptance length and end-to-end output TPS across diverse drafter backbones. As shown in Figure~\ref{fig:intro-main-results}, on DSpark the
six-benchmark mean rises by $5.2\%$ in acceptance length and $6.56\%$ in output TPS at
greedy decoding.

In summary, our key contributions are:
\begin{itemize}
\item We identify the quality--cost trade-off in target conditioning: richer source features improve acceptance, but their capture and aggregation overhead can erase the throughput gain. We introduce \SSM{}, which combines per-draft-layer source mixing with entropy regularization and straight-through clipping to learn sparse supports with little acceptance-length change. At serving, Target Fusion accumulates only the retained source mixtures directly in the target forward, eliminating source-axis concatenation and a separate draft-side aggregation pass.

\item We show that mask slots are difficult to differentiate through attention alone, and introduce SlotMix, a static signed per-channel operator on the residual stream that explicitly differentiates slot representations.

\item We evaluate \sysname{} on SGLang's production serving stack with three representative
backbones (Domino, DSpark, and DFLASH2) on six cross-domain benchmarks. On average, \sysname{}
raises acceptance length by $4.1\%$ (up to $5.9\%$) and output TPS by $4.3\%$ (up to
$13.8\%$).
\end{itemize}

\section{Background \& Related Work}
\label{sec:background}

\subsection{Speculative Decoding}
\label{sec:sd}

Large language model (LLM) inference consists of two phases: \emph{prefill} and \emph{decode}~\cite{leviathan2023fast}.
During prefill, the model processes all tokens of the input context in parallel, producing the \emph{prefix KV cache}
that carries the context information from all computed tokens.
During decode, the model autoregressively generates one token per step by computing the next-token distribution
conditioned on the last token and the cached context.

Speculative decoding~\cite{leviathan2023fast,chen2023accelerating} accelerates the decode phase by employing a
lightweight draft model $\mathcal{M}_d$ to propose $B$ (block size) candidate tokens:
\begin{equation}
\hat{x}_{t+1}, \dots, \hat{x}_{t+B} = \mathcal{M}_d\big(\mathbf{KV}_{\text{prefix}},\ e(x_t)\big),
\label{eq:proposal}
\end{equation}
where the prefix KV cache encodes context information from computed tokens, $e(x_t)$ is the embedding of the
\emph{anchor token} $x_t$, and $\mathcal{M}_d$ outputs $B$ candidate tokens.
The target model $\mathcal{M}_t$ then verifies all candidates in a single parallel forward pass, accepting the
longest matching prefix through greedy sampling or rejection sampling~\cite{leviathan2023fast}.
The target also emits one additional token, called the \emph{bonus token}, from its own distribution,
which serves as the anchor token for the draft's next proposal; a single target forward thus produces up to
$B + 1$ tokens when all candidates are accepted.
The average per-token latency is therefore
\begin{equation}
T_{\text{token}} = \frac{T_{\text{draft}} + T_{\text{verify}}}{\tau},
\label{eq:speedup}
\end{equation}
where $T_{\text{draft}}$ is the draft forward latency, $T_{\text{verify}}$ is the target's parallel verification
latency, and $\tau \in [1, B+1]$ is the expected number of tokens advanced per cycle.
Improving the speedup thus requires either reducing $T_{\text{draft}}$ or $T_{\text{verify}}$, or increasing
the expected acceptance length $\tau$.

\subsection{Block-Parallel Drafting}
\label{sec:block_parallel}

To further improve the speedup, block-parallel drafting generates all $B$ candidate tokens in a single
draft forward pass:
\begin{equation}
\hat{x}_{t+1}, \dots, \hat{x}_{t+B} = \mathcal{M}_d\big(\mathbf{KV}_{\text{prefix}},\ e(x_t),\ \underbrace{\mathrm{M}, \dots, \mathrm{M}}_{B-1 \text{ mask tokens}}\big),
\label{eq:block_input}
\end{equation}
Here, $\mathbf{KV}_{\text{prefix}}$ is the prefix KV cache, and we refer to each position in the block---the anchor
and the mask tokens---as a \emph{slot}, since these positions are processed together as a unit during the forward pass.

Block-parallel drafting eliminates sequential steps and thus reduces $T_{\text{draft}}$,
but yields lower acceptance length than autoregressive models at the same parameter scale.
Recent works~\cite{chen2026dflash,cheng2026dspark} deepen drafters to improve draft quality
and overall $T_{\text{token}}$.
To enrich conditioning while reducing KV-cache generation overhead, these methods aggregate
target hidden states $\mathbf{H}_{\text{target}}$ into per-layer contexts and map them directly
to the draft prefix KV cache:
\begin{equation}
\mathbf{C}^{(l)} = \text{Aggregate}\big(\mathbf{H}_{\text{target}}\big), \qquad
\mathbf{KV}_{\text{prefix}}^{(l)} = \mathbf{C}^{(l)} \mathbf{W}_{kv}^{(l)}.
\label{eq:draft_kv}
\end{equation}
In this formulation, $\mathbf{H}_{\text{target}} \in \R^{L_T \times S \times D}$ is the tensor of target hidden states from
$L_T$ target layers ($S$ denotes the sequence length, $D$ denotes the hidden dimension), and $\mathbf{C}^{(l)} \in \R^{S \times D}$ is the context
for draft layer $l$, where $\mathbf{H}^{(s)}$ denotes the slice of $\mathbf{H}_{\text{target}}$ contributed by target layer $s$.
During the draft model forward pass, the slots attend to the prefix KV cache to absorb
context information, while also attending to each other to enable inter-slot interaction.

Since the draft model forward pass requires $\mathbf{H}_{\text{target}}$ as input (see Eq.~\eqref{eq:draft_kv}), training is decoupled into two stages: the target model first performs a single
prefill pass over the training data to produce $\mathbf{H}_{\text{target}}$ for all tokens (without gradients),
which is then transferred to the draft model as input.

\subsection{Related Work}
\label{sec:related}

Block-parallel drafters replace the per-token sequential loop with a single forward pass over a block of mask tokens.
DFlash~\cite{chen2026dflash} predicts every position of the block independently and conditions the drafter on one fused representation of a few target layers.
Domino~\cite{huang2026domino} decouples causal modeling from autoregressive drafting, and DSpark~\cite{cheng2026dspark} adds sequential heads that rewrite each position's full-vocabulary distribution and schedules the verification length by confidence.
DFLASH2~\cite{inco2026dflash2} instead keeps drafting fully parallel and recovers coherence by selecting among each position's top candidates.
KV-Shot~\cite{liu2026kvshot} uses KV caches to counter the long-range decay of hidden-state conditioning, and H-Spec~\cite{hspec2026} removes the drafter-side KV cache by reusing target KVs in place and injecting hidden states only at the last input position.
DFlare~\cite{zhang2026dflare} widens the conditioning bottleneck by letting each draft layer learn its own combination of a broad set of target layers.
\sysname{} also adopts this per-layer fusion, but goes further along two axes: a sparsity-driven reward that keeps only the useful sources and clips the rest, and a target-side fusion that accumulates the retained mixtures directly in the target forward pass.

\section{Motivation}
\label{sec:motivation}

\paragraph{Observation 1: Richer conditioning improves acceptance length, but its serving overhead can erase the throughput gain.}
\label{sec:obs1}

\begin{figure}[htbp]
\centering
\includegraphics[width=0.48\linewidth]{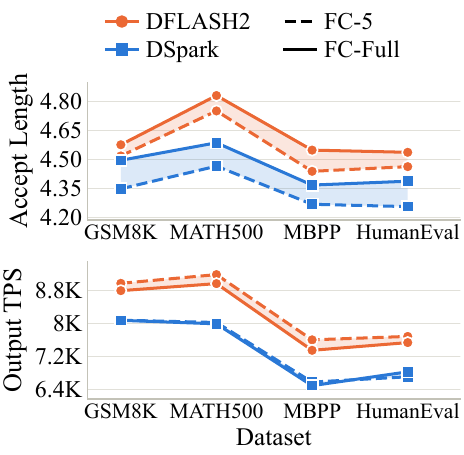}\hfill
\includegraphics[width=0.48\linewidth]{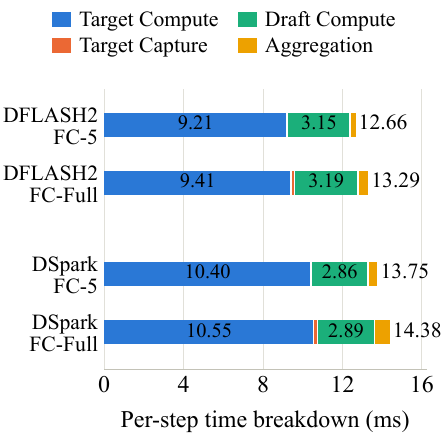}
\caption{Scaling FC (fully connected) conditioning from FC-5 to FC-Full on Qwen3-4B improves acceptance but adds target-capture and aggregation overhead, which lowers throughput (Temperature~$=0$; SGLang serving, concurrency $32$).}
\label{fig:accept_vs_source}
\label{fig:fc_breakdown}
\end{figure}

Equation~\eqref{eq:draft_kv} defines a unified interface for aggregating target hidden states. Recent block-parallel drafters~\cite{chen2026dflash,cheng2026dspark} commonly instantiate this interface by concatenating hidden states from a fixed set of $K$ target layers, followed by an FC projection and RMSNorm. The source set is selected before training and strictly reused during inference:
\begin{equation}
\mathbf{C}_{\mathrm{FC}} = \rms\!\left(\operatorname{concat}\!\left(\mathbf{H}^{(s_1)},\ldots,\mathbf{H}^{(s_K)}\right)\mathbf{W}_c\right),
\label{eq:fc_aggregate}
\end{equation}
where $\mathbf{W}_c \in \R^{KD\times D}$ is shared across draft layers (the implementation stores its transpose, of shape $D\times KD$): one context $\mathbf{C}_{\mathrm{FC}}$ is produced, and each draft layer consumes it through its own key/value projections. Through this large linear transformation, $\mathbf{C}_{\mathrm{FC}}$ converts target hidden representations into features usable by the drafter. We can enrich context conditioning by selecting a larger $K$---for example, extending $K$ to capture all target layers, a configuration we call \textbf{FC-Full}. However, increasing $K$ linearly enlarges the captured hidden-state tensor; the shared projection's $KD^2$ parameters and per-token FLOPs grow linearly with $K$ as well. Capture occurs on every target forward that yields source states---the prefill pass and each verification pass alike---so these costs sit directly on the serving path; Figure~\ref{fig:fc_breakdown} profiles per-verification-step kernel time.

As shown in Figure~\ref{fig:accept_vs_source} (left), we increase $K$ from the default 5 (FC-5) to all $L_T$ target layers (FC-Full) for two block-parallel drafters, DFLASH2 and DSpark. For Qwen3-4B~\cite{qwen3technicalreport}, FC-Full has $K=L_T=36$. FC-Full improves acceptance length on all four evaluation datasets for both drafters, with average gains of $1.77\%$ and $2.88\%$, respectively. However, when served with SGLang~\cite{zheng2024sglang} under greedy decoding (Temperature~$=0$) at concurrency $32$, output TPS instead drops by $1.21\%$ on average across the eight model--dataset comparisons. FC-Full thus exposes a quality--cost trade-off: it can improve acceptance, but its source-capture and projection costs can dominate the serving benefit.

Figure~\ref{fig:fc_breakdown} (right) presents a workload characterization of full-source conditioning, decomposing the additional serving overhead. Raising $K$ adds capture and concatenation costs during target forward, followed by a larger FC aggregation that converts the captured features into the prefix context representations required by the drafter. On average across the two backbones, the share of the target forward spent on capture rises by $1.50$\%, while the share of the draft forward spent on aggregation rises by $6.54$\%. These overheads outweigh the acceptance-length gain enabled by richer conditioning, causing output TPS to decrease instead.

\begin{figure*}[!t]
\centering
\includegraphics[width=\textwidth]{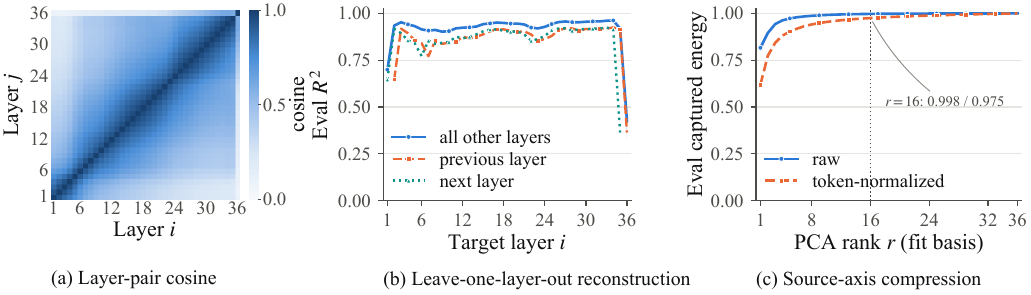}
\caption{Layer-wise redundancy of Qwen3-4B hidden states on a mix of Math (GSM8K) and Chat (MT-Bench) prompts. (a) Per-token cosine similarity across layer pairs. (b) Held-out $R^2$ for leave-one-layer-out reconstruction from the previous, next, or all other layers. (c) Source-axis energy captured by a rank-$r$ PCA basis ($0.998$ raw / $0.975$ token-normalized at $r=16$).}
\label{fig:layer-redundancy}
\end{figure*}

\paragraph{Observation 2: The redundancy in target features used for drafter conditioning.}
\label{sec:obs2}

Current LLMs commonly use pre-RMSNorm Transformer blocks with residual connections~\cite{qwen3technicalreport,zhang2019rmsnorm}, in which each attention or FFN module adds its output back to the residual stream:
\begin{center}
\begin{tikzpicture}[
  font=\small,
  box/.style={draw, rounded corners=1pt, minimum width=1.05cm,
              minimum height=0.6cm, inner sep=1pt},
  sum/.style={draw, circle, inner sep=0.6pt, minimum size=0.4cm},
  arr/.style={-{Stealth[length=1.5mm]}, semithick},
  lbl/.style={font=\scriptsize, inner sep=1.5pt},
]
\node (h0) at (0,0) {$\mathbf{H}_{i-1}$};
\node[box] (a)  at (1.95,0) {$\Attn_i$};
\node[sum] (p1) at (3.45,0) {$+$};
\node[box] (f)  at (5.25,0) {$\mathrm{FFN}_i$};
\node[sum] (p2) at (6.75,0) {$+$};
\node (h1) at (7.75,0) {$\mathbf{H}_i$};
\draw[arr] (h0) -- (a) node[midway, above=2pt, lbl] {Norm};
\draw[arr] (a) -- (p1);
\draw[arr] (p1) -- (f) node[midway, above=2pt, lbl] {Norm};
\draw[arr] (f) -- (p2);
\draw[arr] (p2) -- (h1);
\draw[arr] (0.5,0) -- (0.5,0.82) -- (3.45,0.82) -- (p1.north);
\draw[arr] (3.95,0) -- (3.95,-0.82) -- (6.75,-0.82) -- (p2.south);
\node[lbl] at (3.45,-0.42) {$\mathbf{U}_i$};
\end{tikzpicture}
\end{center}
Formally, layer $i$ applies them as
\begin{equation}
\begin{aligned}
\mathbf{U}_i &= \mathbf{H}_{i-1} + \Attn_i\!\left(\rms(\mathbf{H}_{i-1})\right),\\
\mathbf{H}_i &= \mathbf{U}_i + \mathrm{FFN}_i\!\left(\rms(\mathbf{U}_i)\right).
\end{aligned}
\label{eq:residual_stream}
\end{equation}
Here, $\mathbf{H}_{i-1}$ and $\mathbf{H}_i$ are the outputs of target layers $i-1$ and $i$, respectively, and $\mathbf{U}_i$ is the intermediate representation after the attention residual update. Since both increments are added to the same stream, $\mathbf{H}_i$ is a running sum of the updates made by every preceding layer and thus carries substantial information already present in earlier outputs.

Figure~\ref{fig:layer-redundancy} quantifies this redundancy on real inference data from Math and Chat prompts, consistent with reports that deeper layers are highly redundant~\cite{gromov2025unreasonable,men2024shortgpt}. Neighbouring layers are nearly identical: the mean per-token cosine similarity between their hidden states~\cite{kornblith2019similarity,jiang2024tracing} is $0.932$ for adjacent layers, falling to $0.490$ at distance $16$ (Figure~\ref{fig:layer-redundancy}a). Beyond such pairwise similarity, each layer is largely reconstructible from its neighbours: the best scalar multiple of a single neighbouring layer reaches a mean $R^2$ of $0.865$, and a ridge-regularized combination of all other layers~\cite{hoerl1970ridge} reaches $0.917$ (the final layer is the hardest, $R^2=0.42$; Figure~\ref{fig:layer-redundancy}b), where $R^2=1-\|\mathbf{H}_i-\hat{\mathbf{H}}_i\|_F^2/\|\mathbf{H}_i\|_F^2$. Finally, the source axis itself is strongly low-rank: a rank-$16$ PCA basis~\cite{jolliffe2002principal} retains $99.75\%$ of the source-axis energy, i.e., of its total variance, and $97.55\%$ after each token is normalized to unit norm (Figure~\ref{fig:layer-redundancy}c).

Taken together, the observations above constrain what this context should be: richer conditioning improves acceptance length, yet the sources are largely redundant, so capturing and projecting all of them buys little. A fixed sparse set such as FC-$K$ (Eq.~\eqref{eq:fc_aggregate}) removes that cost, but it produces a single shared context, committing every draft layer to one set chosen before training. We therefore let each draft layer weight the sources itself, forming its conditioning context as a static weighted sum of target-layer outputs:
\begin{equation}
\begin{aligned}
\mathbf{C}^{(l)} &= \rms_l\!\left(\sum_{s=1}^{K} g_{l,s}\,\mathbf{H}^{(s)}\right),\\
\mathbf{g}_l &= \softmax(\boldsymbol{\ell}_l/\tau_g)
\end{aligned}
\label{eq:scalar_aggregation}
\end{equation}
where $\boldsymbol{\ell}_l \in \R^K$ is the learned logit vector of draft layer $l$ and $\tau_g$ is a softmax temperature. The gate weights are learned during training and fixed during inference.

\begin{figure}[htbp]
\centering
\includegraphics[width=\columnwidth]{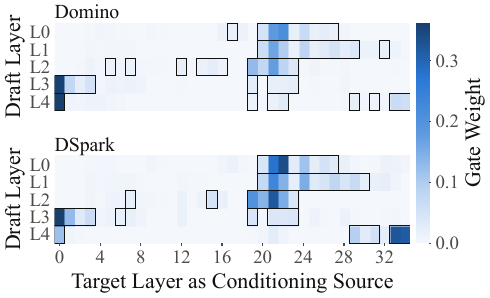}
\caption{Learned source-aggregation weights after three-epoch PerfectBlend~\cite{xu2024perfectblendredefiningrlhf} training on Qwen3-4B. For each draft layer, outlined cells mark the smallest set of sources that covers $90\%$ of its gate mass.}
\label{fig:gate-heatmap}
\end{figure}

We train this vanilla form on PerfectBlend~\cite{xu2024perfectblendredefiningrlhf} for three epochs over its $1.4$M prompts, with Qwen3-4B as the target. As Figure~\ref{fig:gate-heatmap} shows, the learned weights are far from uniform: for every draft layer, only $6$--$11$ of the $K$ sources are needed to cover $90\%$ of its gate mass (outlined cells), and the selected sets are layer-specific, with a mean pairwise Jaccard overlap of only $0.23$--$0.26$. This concentration emerges from a fully accessible source set rather than from a pruning rule.

These naturally concentrated gates suggest a direct deployment optimization for the full-source weighted sum in Eq.~\eqref{eq:scalar_aggregation}. After training, low-weight sources can be hard-clipped, leaving a sparse capture set shared by the draft layers:
\begin{equation}
\widetilde g_{l,s}=g_{l,s}\mathbf{1}[g_{l,s}\geq\theta_c],
\qquad
\mathcal A(\theta_c)=\{s:\exists l,\ \widetilde g_{l,s}>0\}.
\label{eq:sparse-export}
\end{equation}
Here, $\theta_c=1/(\nu K)$, and $\nu$ controls the clipping threshold relative to the uniform gate $1/K$.
Serving then captures only $\{\mathbf{H}^{(s)}:s\in\mathcal A(\theta_c)\}$ and aggregates these retained sources, reducing the target-side capture and draft-side aggregation overheads characterized in Observation~1 (Figure~\ref{fig:fc_breakdown}). The concentrated gates therefore provide a way to retain richer conditioning while reducing its serving cost.

\paragraph{Observation 3: Slot representations are hard to differentiate because attention's two roles compete for one set of weights.}
\label{sec:obs3}

Every mask slot in Eq.~\eqref{eq:block_input} starts from the same embedding $\mathbf e(m)$, and slot $0$ carries only the anchor's $\mathbf e(a)$. Attention is the only module that can both mix the slots and differentiate their representations, so it carries the burden of telling them apart. It must, however, serve two roles at once: each slot attends to the prefix to absorb the injected conditioning, and to the other slots to interact. Both roles read the same projections,
\begin{equation}
\mathbf Q=\mathbf X\mathbf W_Q,\quad \mathbf K=\mathbf X\mathbf W_K,\quad \mathbf V=\mathbf X\mathbf W_V,
\label{eq:qkv}
\end{equation}
so a mask slot's query carries no distinction its input did not already carry. Rotary positional encoding~\cite{su2024roformer} is applied to $\mathbf q_i$ and $\mathbf k_j$ on top of that shared content, with $\mathbf R_i$ the position-$i$ rotation, and the score between two mask slots reduces to
\begin{equation}
\mathbf q_i^{\top}\mathbf k_j=\big(\mathbf R_i\mathbf q\big)^{\top}\big(\mathbf R_j\mathbf k\big)=\mathbf q^{\top}\mathbf R_{j-i}\,\mathbf k,
\label{eq:slot-score}
\end{equation}
a function of the relative offset alone. Attention among mask slots is therefore fixed by position before any content arrives: at shallow layers the slots differ only in which neighbouring positions they average, and that average is a convex combination of near-identical values. The same projections also serve the slot's prefix attention, so the two roles share one parameterization.

These factors can make it difficult for slot representations to diverge, contributing to duplicate candidates in high-entropy regimes such as open-ended chat~\cite{huang2026domino}. Differentiating the slot representations therefore calls for an efficient mechanism that mixes them beyond a convex combination, which attention cannot provide on its own.

\section{Method}
\label{sec:method}

\subsection{Design Overview}
\label{sec:design-overview}

\begin{figure}[htbp]
\centering
\includegraphics[width=\columnwidth]{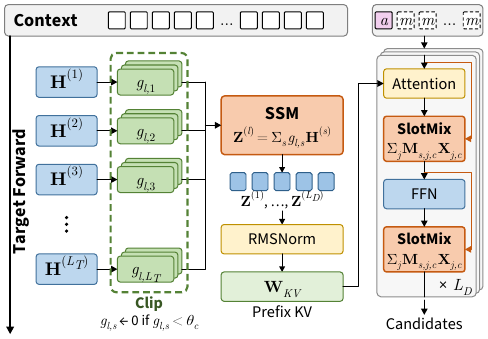}
\caption{Overview of \sysname. During the target forward, \SSM{} weights each target hidden state by a static gate $g_{l,s}$ and clips gates below $\theta_c$ to zero, so the mixture is sparse, reducing capture and aggregation overhead. The retained mixture $\mathbf Z^{(l)}$ of each draft layer then passes through RMSNorm and $\mathbf W_{KV}$ to form that layer's prefix KV. In every draft layer, SlotMix mixes the $B$ slots with a signed, per-channel table after each residual addition.}
\label{fig:dsift-overview}
\end{figure}

Figure~\ref{fig:dsift-overview} summarizes \sysname, which combines two mechanisms along the path from target features to draft states. On the left and in the middle, \SSM{} (Section~\ref{sec:gatepool}) replaces dense source aggregation with learned sparse mixing: static gates weight the target hidden states, gates below $\theta_c$ are clipped to reduce capture overhead, and the retained states are accumulated inside the target forward into one context per draft layer, which RMSNorm and $\mathbf W_{KV}$ map to the prefix KV (Observations~1 and~2). On the right, inside each draft layer, SlotMix (Section~\ref{sec:slotmix}) applies a static signed operator along the slot axis after every residual addition, giving slot mixing that a convex attention combination cannot express (Observation~3). Section~\ref{sec:system-design} describes the serving data path and kernel fusions that realize both mechanisms in the deployed drafter.

\subsection{Sparsity-Driven Source Mixing}
\label{sec:gatepool}

Observations~1 and~2 show that the target hidden states fed to the drafter are redundant, and that a drafter trained with the task loss alone already concentrates on a few sources (Figure~\ref{fig:gate-heatmap}). \SSM{} keeps the per-draft-layer weighted sum of Eq.~\eqref{eq:scalar_aggregation}, reads the mixing weights $\mathbf{g}_l=\softmax(\boldsymbol{\ell}_l/\tau_g)$ from a static gate-logit table, and adds a sparsity penalty that pushes the concentration further:
\begin{equation}
\mathcal L_{\mathrm{total}}=\mathcal L_{\mathrm{task}}+\lambda\,\mathcal L_{\mathrm{sparse}},
\label{eq:total-loss}
\end{equation}
where $\lambda$ is the weight of the sparsity penalty relative to the task loss. Sparse here means that most entries of $\mathbf{g}_l$ are zero, so that a draft layer mixes only a few sources.

\paragraph{Per-layer entropy regularization.}
We therefore regularize the mixing distribution of each draft layer:
\begin{equation}
\begin{aligned}
\mathcal L_{\mathrm{sparse}}
&=\frac{1}{L_D}\sum_{l=1}^{L_D}\mathcal H(\mathbf{g}_l),\\
\mathcal H(\mathbf{g}_l)&=-\sum_{s=1}^{K}g_{l,s}\log g_{l,s}.
\end{aligned}
\label{eq:gate-entropy}
\end{equation}
Minimizing $\mathcal H(\mathbf{g}_l)$ drives $\mathbf{g}_l$ towards a one-hot row, i.e., towards the sparse solution defined above. Three properties make this the right place to ask for it. (i) The penalty is per-layer by construction, so draft layers stay free to keep different sources, which is what Figure~\ref{fig:gate-heatmap} leads us to expect. (ii) It acts on the post-softmax weights and is therefore invariant to a shift of the logits, since $\softmax(\boldsymbol{\ell}_l+c)=\softmax(\boldsymbol{\ell}_l)$ for any $c$. (iii) It is bounded, $0\leq\mathcal H\leq\log K$, and its minimum is attained by a one-hot row, so the penalty can never clip all sources of a layer.

\paragraph{Clipping during training.}
Entropy regularization can shrink gate weights but cannot make them exactly zero through a softmax. We therefore apply the export-time clip of Eq.~\eqref{eq:sparse-export} during training as well, with $\theta_c=1/(\nu K)$ fixed per family, so that the drafter trains with the same clipped forward pass used at serving. A naive hard mask would block gradients to clipped gates and prevent them from re-entering the support. We therefore use a straight-through estimator~\cite{bengio2013estimating},
\[
\widetilde{\mathbf{g}}=\mathbf{g}+\operatorname{stopgrad}(\mathbf{g}\odot\mathbf{m}-\mathbf{g}),
\qquad
m_{l,s}=\mathbf{1}[g_{l,s}\geq\theta_c],
\]
which produces exact zeros in the forward pass while preserving an identity backward path for every gate.

\paragraph{Effects of entropy regularization and clipping.}
\begin{figure}[htbp]
\centering
\includegraphics[width=\columnwidth]{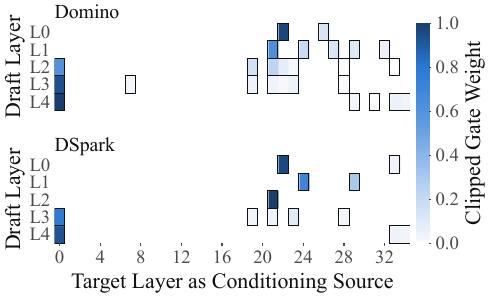}
\caption{Gate weights after entropy-regularized training with clipping, for Domino (top) and DSpark (bottom) on Qwen3-4B, with $\lambda=0.01$ and clip threshold $\theta_c=1/(\nu K)$ at $\nu=10$. Outlined cells are the retained sources; cells without an outline are clipped to zero.}
\label{fig:gate-heatmap-clip}
\end{figure}
Figure~\ref{fig:gate-heatmap-clip} shows the gates after entropy-regularized training. Compared with the vanilla gates of Figure~\ref{fig:gate-heatmap}, the entropy regularization leads the drafter to learn a sparser pattern: Domino retains $[2,5,7,7,5]$ sources in its five draft layers, and DSpark retains $[2,2,1,5,3]$. The retained sets differ across draft layers, and their unions contain $15$ and $10$ sources, respectively, demonstrating that the learned supports are layer-specific.

\begin{figure}[htbp]
\centering
\includegraphics[width=\columnwidth]{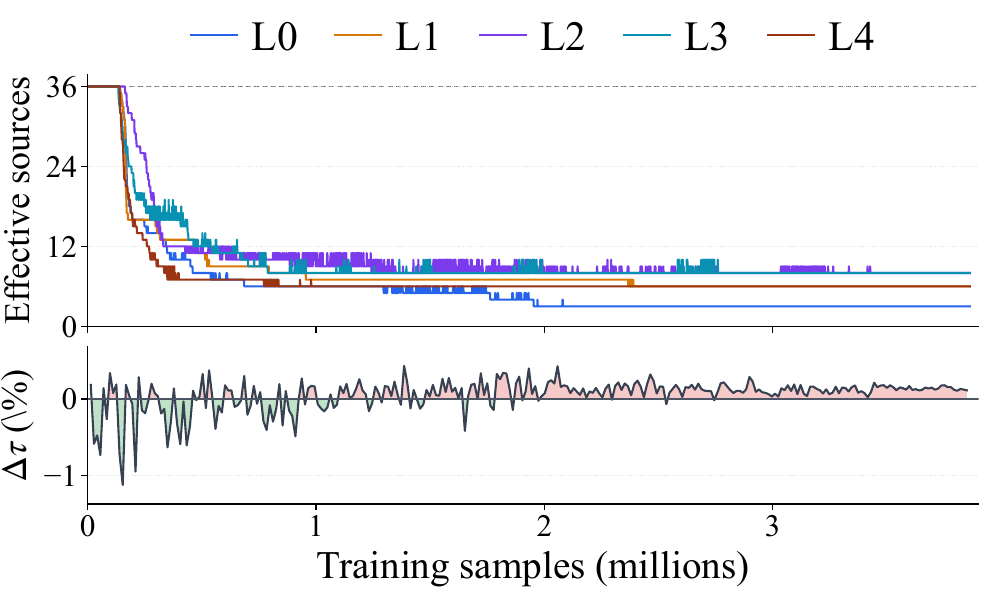}
\caption{Entropy and clip training on Qwen3-4B, for Domino. Top: effective source counts across five draft layers. Bottom: same-step evaluation acceptance-length delta ($\Delta\tau$) against the unpruned baseline.}
\label{fig:gate-training-curves}
\end{figure}
Figure~\ref{fig:gate-training-curves} tracks the effective source counts (the sources that survive the clip) and the acceptance length during Domino training. The counts fall and then level off, while the final acceptance length is $0.11\%$ above the unpruned baseline. The corresponding change for DSpark is $-0.06\%$. Thus, entropy regularization and clipping substantially reduce the support with little change in acceptance length.

\paragraph{Offline support export.}
Because the gate table is input-independent, the clipped support is fixed after training. We therefore evaluate the clip once at export and bake the resulting mask into the exported model, so that serving uses the capture set $\mathcal A(\theta_c)$ of Eq.~\eqref{eq:sparse-export}. It materializes only the target layers in that set, rather than all $K$ layers required by dense aggregation. Section~\ref{sec:system-design} describes how the retained source mixtures are accumulated during the target forward pass.

\FloatBarrier

\subsection{SlotMix: Signed Slot Operators on the Residual Stream}
\label{sec:slotmix}

\paragraph{Operator.}
Observation~3 leaves one requirement: the slots need a differentiating path of their own, one that does not draw on the capacity attention spends reading the prefix and that can subtract one slot from another rather than only averaging them. SlotMix supplies it with a static mixer $\mathbf{M}$ along the slot axis. Let $\mathbf{X}_i\in\R^{B\times D}$ be the residual states of the $B$ slots at boundary $i$,
\begin{equation}
\Mix(\mathbf{X})[s,c]=\sum_{j=1}^{B}\mathbf{M}^{(i)}[s,j,c]\,\mathbf{X}[j,c],
\label{eq:slotmix-channel}
\end{equation}
with one table per residual boundary, initialized to the identity so that training starts from the unmodified drafter (Figure~\ref{fig:dsift-overview}, right).

\paragraph{Relieving attention.}
$\mathbf M$ acts on the residual stream and is computed from the residual state alone. It adds no parameters to $\mathbf Q,\mathbf K,\mathbf V$ and no extra heads, so slot differentiation no longer has to be expressed through the weights attention uses to read the prefix. This separates the two roles Observation~3 finds in competition: attention can focus on prefix conditioning, while SlotMix carries slot differentiation on a static path that every block traverses. The positional signal is split the same way: attention retains its rotary encoding for the prefix, while $\mathbf M[s,j,c]$ is indexed by the slot pair and encodes the offset $j-s$ directly, without a positional encoding of its own. Position therefore has two paths instead of one contested path, $\mathbf Q\mathbf K^{\top}$ for prefix conditioning and $\mathbf M$ for relative slot relations.

\paragraph{Signed, per-channel mixing.}
Two things separate $\mathbf M$ from attention's slot-mixing weights. First, it is signed and not constrained to be convex, so a slot can subtract another slot's representation from its own instead of only averaging over it; sigmoid activations remove this signed cancellation, while softmax over slots additionally restricts mixing to convex combinations. Second, it is per-channel: each of the $D$ channels carries its own $B\times B$ table, whereas attention mixes slots through one scalar map per head, shared across every channel of that head. The operator's freedom therefore grows with the hidden width rather than being capped by the $B^2$ slot pairs alone.

\paragraph{Placement.}
Equation~\eqref{eq:slotmix-channel} can be inserted at three points of a pre-norm residual block (Eq.~\eqref{eq:residual_stream}), where $\mathbf X_i$ is the residual input and $\Phi_i$ denotes an attention or FFN module:
\begin{align}
\mathbf{X}_{i+1}&=\mathbf{X}_i+\Phi_i(\Mix(\rms(\mathbf{X}_i))),\notag\\
\mathbf{X}_{i+1}&=\mathbf{X}_i+\Mix(\Phi_i(\rms(\mathbf{X}_i))),\notag\\
\mathbf{X}_{i+1}&=\Mix(\mathbf{X}_i+\Phi_i(\rms(\mathbf{X}_i))).
\label{eq:slotmix}
\end{align}
The first two leave the residual stream untouched, so their mixing acts on the module update alone and never on the accumulated state that later blocks read. Placing $\Mix$ after the residual addition is the only option that reaches both, and Section~\ref{sec:exp-components} compares all three.

\paragraph{Cost.} At one boundary, mixing the block's $B$ slots costs $B^2D$ multiply--accumulate operations per sequence position, or $2L_DB^2D$ across the $2L_D$ boundaries the block traverses. A $D\times D$ projection applied to the same $B$ slots costs $BD^2$, so the mixer requires $B/D$ as many multiply--accumulate operations.

\subsection{System Design}
\label{sec:system-design}

\paragraph{Target Fusion for source mixing.}
SSM training retains the full source interface, while deployment exports sparse gates and their union capture set. Instead of materializing the retained hidden states and aggregating them separately in the drafter, Target Fusion performs a streaming reduction inside the target forward. Starting from zero, each draft layer accumulates every retained hidden state as it is produced:
\begin{equation}
\mathbf{Z}^{(l)} \leftarrow \mathbf{Z}^{(l)} + \widetilde g_{l,s}\mathbf{H}^{(s)},
\qquad l=1,\ldots,L_D.
\label{eq:target-accumulate}
\end{equation}
The accumulated tensor is the pre-normalization sum of Eq.~\eqref{eq:scalar_aggregation}, so each draft layer's context is $\mathbf{C}^{(l)}=\rms_l(\mathbf{Z}^{(l)})$. The accumulated per-draft-layer tensors pass directly to the existing RMSNorm and key/value projections, eliminating source-axis concatenation, a full retained-source activation tensor, and a separate draft-side aggregation pass.

\paragraph{SlotMix operator fusion.}
At each residual boundary, the serving path evaluates the post-residual form of Eq.~\eqref{eq:slotmix}.
Residual addition is elementwise, while slot mixing and RMSNorm perform reductions along the slot and channel axes, respectively. Since all three operations act on the same $B\times D$ residual tile, we fuse them into a single kernel. The kernel keeps intermediate values and normalization statistics on chip, producing both the updated residual stream and the normalized input to the next module without separate kernel launches for each stage.

\section{Experiments}
\label{sec:exp}

\begin{table*}[!t]
\centering
\caption{Acceptance length $\tau$ on the six benchmarks. For each benchmark, the two columns report decoding at temperature $0$ and temperature $1.0$ with top-$p$ $1.0$. Bold marks the best value in each column, i.e., per benchmark and per sampling setting.}
\label{tab:main}
\footnotesize
\setlength{\tabcolsep}{4pt}
\renewcommand{\arraystretch}{1.08}
\begin{tabular}{l *{14}{c}}
\toprule
 & \multicolumn{2}{c}{GSM8K} & \multicolumn{2}{c}{MATH-500} & \multicolumn{2}{c}{MBPP} & \multicolumn{2}{c}{HumanEval} & \multicolumn{2}{c}{Arena-Hard} & \multicolumn{2}{c}{MT-Bench} & \multicolumn{2}{c}{mean} \\
\cmidrule(lr){2-3}\cmidrule(lr){4-5}\cmidrule(lr){6-7}\cmidrule(lr){8-9}\cmidrule(lr){10-11}\cmidrule(lr){12-13}\cmidrule(lr){14-15}
 & $T{=}0$ & $T{=}1$ & $T{=}0$ & $T{=}1$ & $T{=}0$ & $T{=}1$ & $T{=}0$ & $T{=}1$ & $T{=}0$ & $T{=}1$ & $T{=}0$ & $T{=}1$ & $T{=}0$ & $T{=}1$ \\
\midrule
DFLASH2 & 8.717 & 7.700 & 8.510 & 6.663 & 7.017 & 6.287 & 7.227 & 6.447 & 4.287 & 3.813 & 4.050 & 3.777 & 6.634 & 5.781 \\
\emph{w/ \sysname} & 9.007 & 7.917 & \textbf{8.837} & 6.873 & 7.213 & 6.437 & 7.383 & 6.657 & 4.477 & 3.943 & 4.173 & 3.927 & 6.848 & 5.959 \\
\midrule
DSpark & 8.657 & 7.913 & 8.303 & 6.917 & 7.167 & 6.430 & 7.237 & 6.660 & 4.240 & 3.883 & 4.090 & 3.937 & 6.616 & 5.957 \\
\emph{w/ \sysname} & \textbf{9.087} & \textbf{8.297} & 8.787 & \textbf{7.323} & \textbf{7.480} & \textbf{6.723} & \textbf{7.660} & \textbf{7.043} & 4.473 & \textbf{4.060} & 4.280 & \textbf{4.107} & \textbf{6.961} & \textbf{6.259} \\
\midrule
Domino & 8.580 & 7.257 & 8.370 & 6.070 & 7.087 & 6.023 & 7.270 & 6.193 & 4.347 & 3.617 & 4.173 & 3.813 & 6.638 & 5.496 \\
\emph{w/ \sysname} & 8.897 & 7.513 & 8.797 & 6.360 & 7.330 & 6.213 & 7.620 & 6.393 & \textbf{4.573} & 3.770 & \textbf{4.323} & 3.997 & 6.923 & 5.708 \\
\bottomrule
\end{tabular}
\end{table*}

\begin{figure*}[!t]
\centering
\includegraphics[width=\textwidth]{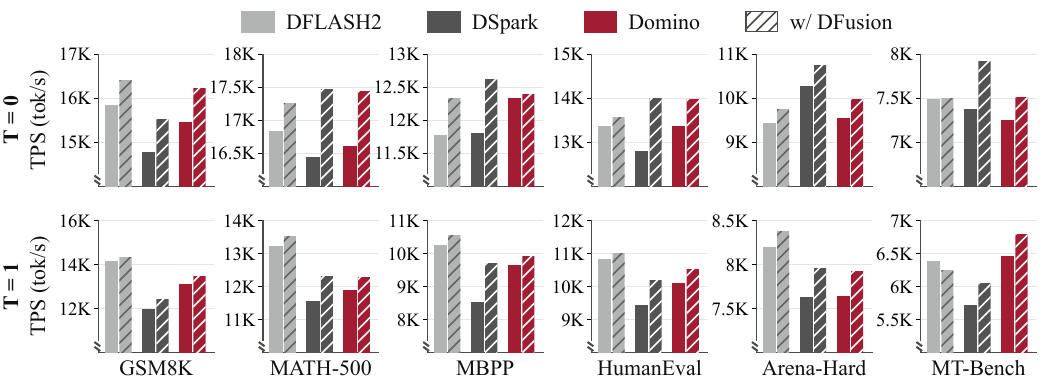}
\caption{Output TPS measured with SGLang at concurrency $32$. The two rows show decoding at temperature $0$ and temperature $1.0$ with top-$p$ $1.0$.}
\label{fig:main-tps}
\end{figure*}

\subsection{Experiment Setup}
\label{sec:exp-setup}

\paragraph{Models and evaluations.}
We evaluate the gain of adding \sysname{} to three released drafters---DFLASH2~\cite{inco2026dflash2}, DSpark~\cite{cheng2026dspark}, and Domino~\cite{huang2026domino}---with Qwen3-4B~\cite{qwen3technicalreport} as the target, served on one NVIDIA H100 with SGLang~\cite{zheng2024sglang}. We cover three domains: math reasoning, code generation, and open-ended dialogue. For math reasoning we use GSM8K~\cite{cobbe2021gsm8k} and MATH-500~\cite{hendrycks2021math}; for code generation, HumanEval~\cite{chen2021humaneval} and MBPP~\cite{austin2021programsynthesislargelanguage}; for dialogue, MT-Bench~\cite{zheng2023mtbench} and Arena-Hard~\cite{li2025arenahard}. We report acceptance length $\tau$. Greedy (Temperature~$=0$) and sampled (Temperature~$=1.0$, top-$p$~$1.0$) decoding are measured separately.

\paragraph{Training setup.}
We train on a $1.30$M-prompt mixture: $710$k prompts sampled from Open-PerfectBlend~\cite{xu2024perfectblendredefiningrlhf} and $586$k from the SFT set released with Step 3.5 Flash~\cite{huang2026step35flashopen}. Each run uses a single node of $8\times$ H100 GPUs for three epochs. Some ablations instead use ShareGPT~\cite{sharegpt} for two epochs as a cheaper proxy. All runs are built on SpecForge~\cite{li2026specforge,specforge2025}, and the three baselines keep the released default architecture configuration of their drafters.

\paragraph{Implementation details.}
The draft backbone uses a block of $B{=}16$ slots and $L_D{=}5$ layers over $K{=}36$ target sources. Domino's GRU configuration, DSpark's loss ratios, and the remaining backbone settings follow the open-source configuration recommended by SpecForge~\cite{specforge2025}. The \SSM{} parameters of Section~\ref{sec:gatepool} use $\lambda{=}0.01$ for Domino, $0.01$ for DSpark, and $0.2$ for DFLASH2.

\subsection{Main Results}
\label{sec:exp-main}

\paragraph{Acceptance Length.}
Table~\ref{tab:main} reports acceptance length $\tau$ on six benchmarks for the three drafter families. Under greedy decoding, \sysname{} improves the six-benchmark mean by $3.2\%$ for DFLASH2, $5.2\%$ for DSpark, and $4.3\%$ for Domino. Gains reach up to $4.4\%$, $5.8\%$, and $5.2\%$, respectively. The trend persists under sampled decoding: the mean gains are $3.1\%$, $5.1\%$, and $3.9\%$, while gains reach up to $4.0\%$, $5.9\%$, and $4.8\%$, respectively. All $36$ family--benchmark--temperature cells improve. These consistent gains across drafter architectures, task domains, and decoding regimes demonstrate \sysname's robustness as a plug-and-play speculative-decoding optimization.

\paragraph{Serving throughput.}
Figure~\ref{fig:main-tps} reports output TPS at concurrency $32$ with SGLang serving. \sysname{} improves the six-benchmark mean for all three families under both decoding regimes, with average gains ranging from $2.8\%$ to $6.6\%$ under greedy decoding and from $1.7\%$ to $7.0\%$ under sampled decoding. Overall, \sysname's serving advantage arises not only from higher acceptance length; the framework optimizations described in Section~\ref{sec:system-design} are also important for converting additional accepted tokens into end-to-end throughput.

\subsection{Ablation Study}
\label{sec:exp-components}

\begin{figure}[htbp]
\centering
\includegraphics[width=\columnwidth]{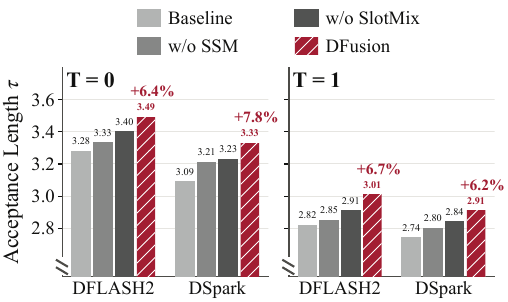}
\caption{Mean acceptance length $\tau$ on the ShareGPT two-epoch ablation checkpoints. Left: greedy decoding (temperature $0$); right: sampled decoding (temperature $1.0$, top-$p$ $1.0$).}
\label{fig:components}
\end{figure}

\paragraph{Component contributions.}
Figure~\ref{fig:components} isolates the contributions of SSM and SlotMix on two-epoch ablation checkpoints, trained on ShareGPT. Each mechanism improves acceptance over the baseline on its own. Relative to the full \sysname, removing SSM reduces acceptance length by $4.3\%$ on average across both families and temperatures, while removing SlotMix reduces it by $2.7\%$. Their combination achieves the highest acceptance in every case, with gains close to additive.

\begin{figure}[htbp]
\centering
\includegraphics[width=\columnwidth]{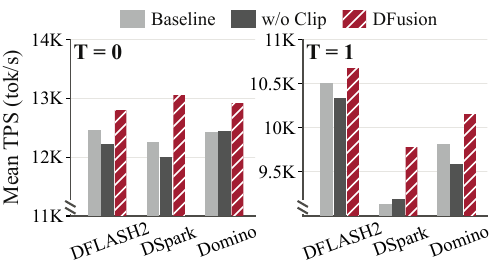}
\caption{Effect of clipping on serving at concurrency $32$. Bars report output TPS averaged with equal weight over the six benchmarks. Each family compares the baseline, SSM without clipping (\emph{w/o Clip}), and \sysname{} with clipping and target fusion enabled (\emph{w/ Clip}).}
\label{fig:clip-serving-ablation}
\end{figure}

\paragraph{Clipping and Target Fusion.}
\label{sec:exp-fusion-ablation}
Figure~\ref{fig:clip-serving-ablation} evaluates whether SSM's learned sparsity is exploited during serving. Enabling Clip prunes the source set to the learned support and simultaneously enables target fusion, allowing the target model to accumulate only the retained source mixtures directly during its forward pass (Section~\ref{sec:system-design}). Without clipping, mean TPS stays between $-2.3\%$ and $+0.6\%$ of the baseline despite the acceptance gain; with it, mean TPS rises by $3.3\%$ to $8.7\%$ over the unclipped arm and by $1.6\%$ to $7.0\%$ over the baseline, and is the best of the three configurations for every family at both temperatures. SSM therefore provides the acceptance gains, while Clip and Target Fusion are essential for realizing the corresponding serving benefit.

\paragraph{Operator form and placement.}
Table~\ref{tab:slot-variants} separates the effect of SlotMix's placement from that of its operator form. The residual boundary performs best among the tested placements: moving signed mixing to the read site (immediately after RMSNorm) or the write site (immediately after the attention or FFN output) reduces acceptance by at most $1.7\%$ and $2.0\%$, respectively. In contrast, replacing the signed operator with a sigmoid-parameterized one causes a much larger degradation, up to $38.4\%$. The decisive factor is therefore a signed, non-convex mixing operator, rather than the mere presence of additional slot interactions, consistent with Observation~3: attention already averages across slots, and what the block lacks is mixing that can also subtract.

\begin{table}[!tb]
\centering
\caption{Mean acceptance length $\tau$ on the ShareGPT two-epoch ablation checkpoints. Slot-operator form and placement: \emph{read} and \emph{write} are the two alternative placements of the mixing operation, and \emph{sigmoid} replaces the signed operator with a sigmoid-parameterized one.}
\label{tab:slot-variants}
\footnotesize
\setlength{\tabcolsep}{4pt}
\begin{tabular}{l cc cc}
\toprule
 & \multicolumn{2}{c}{DFLASH2} & \multicolumn{2}{c}{DSpark} \\
\cmidrule(lr){2-3}\cmidrule(lr){4-5}
 & $T{=}0$ & $T{=}1$ & $T{=}0$ & $T{=}1$ \\
\midrule
\sysname & \textbf{3.49} & \textbf{3.01} & \textbf{3.33} & \textbf{2.91} \\
read                   & 3.43 & 2.96 & 3.32 & 2.90 \\
write                  & 3.44 & 2.95 & 3.30 & 2.90 \\
sigmoid                & 2.64 & 2.36 & 2.05 & 1.90 \\
\bottomrule
\end{tabular}
\end{table}

\subsection{Parameter Sensitivity}
\label{sec:exp-sensitivity}

\begin{figure}[htbp]
\centering
\includegraphics[width=\columnwidth]{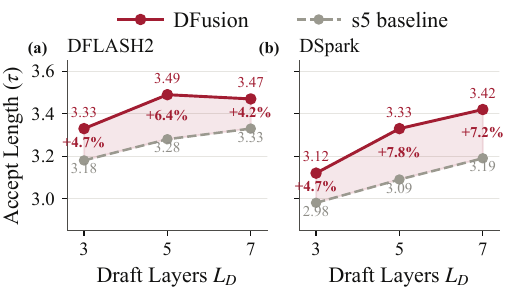}
\caption{Mean acceptance length $\tau$ on the ShareGPT two-epoch ablation checkpoints, at each draft depth $L_D$. Greedy decoding (temperature $0$).}
\label{fig:layers}
\end{figure}

\paragraph{Draft depth.}
Figure~\ref{fig:layers} sweeps $L_D\in\{3,5,7\}$ draft layers for DFLASH2 and DSpark on the two-epoch ablation checkpoints. \sysname{} raises acceptance length by $4.7\%$, $6.4\%$, and $4.2\%$ at $L_D{=}3,5,7$ for DFLASH2, and by $4.7\%$, $7.8\%$, and $7.2\%$ for DSpark, showing that its benefit is not tied to a particular backbone configuration.

\begin{figure}[htbp]
\centering
\includegraphics[width=\columnwidth]{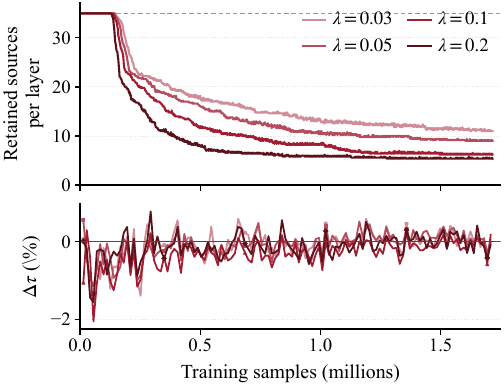}
\caption{Entropy-weight ($\lambda$) ablation on DFLASH2. Top: retained sources per draft layer, averaged over the five draft layers. Bottom: change in acceptance length $\tau$ against the unpruned baseline.}
\label{fig:lambda-ablation}
\end{figure}

\paragraph{Entropy weight.}
Figure~\ref{fig:lambda-ablation} varies the entropy weight $\lambda\in\{0.03,0.05,0.1,0.2\}$ on DFLASH2 with the remaining recipe and clip threshold fixed. The retained support per draft layer falls from $11.0$ to $5.4$ sources, while same-step acceptance length stays within $\pm0.2\%$ of the unpruned baseline. A larger $\lambda$ therefore buys more sparsity at almost no acceptance cost, which confirms that the sparsity motivating Observation~1 (Section~\ref{sec:obs1}) is present on the source axis.

\section{Conclusion}
\label{sec:conclusion}

We presented \sysname, a plug-and-play architecture that treats block-parallel speculative decoding as a joint learning and serving problem. \SSM{} combines per-draft-layer source mixing with entropy regularization and straight-through clipping to retain rich target conditioning under a static sparse support. Target Fusion realizes this support through streaming accumulation in the target forward, while SlotMix mixes slots through signed per-channel operators at residual boundaries, offering the non-convex freedom that attention lacks, through fused draft kernels. On six benchmarks with Qwen3-4B and SGLang, \sysname{} consistently improves acceptance length and output TPS across all three drafter families and both decoding regimes. Ablations confirm that these gains require both algorithmic mechanisms and their serving realizations: SSM and SlotMix improve drafting quality, while clipping and fusion turn these improvements into end-to-end throughput. More broadly, \sysname{} shows that speculative drafters should be designed around the joint goals of richer representations and efficient execution, rather than optimizing acceptance length in isolation.

% Use the standard bibliography command so that Overleaf/latexmk schedules
% BibTeX and the reruns needed to resolve citations. The committed main.bbl
% stays in the package for arXiv's pre-generated-bbl path; regenerate it with
% `bibtex main` after editing references.bib.
\bibliographystyle{plainnat}
\bibliography{references}

\end{document}